\documentclass[letterpaper]{article} 
\usepackage{aaai2027}  
\usepackage[hyphens]{url}  
\usepackage{graphicx} 
\usepackage{natbib}  
\usepackage{caption} 
\usepackage{algorithm}
\usepackage{algpseudocode}
\usepackage{amsmath, amssymb}
\usepackage{multirow}
\usepackage{makecell}
\usepackage{wasysym}
\usepackage{colortbl}
\definecolor{ourrowcolor}{RGB}{240, 240, 240}  

\usepackage{newfloat}
\usepackage{listings}
\DeclareCaptionStyle{ruled}{labelfont=normalfont,labelsep=colon,strut=off} 
\floatstyle{ruled}
\newfloat{listing}{tb}{lst}{}
\floatname{listing}{Listing}
\usepackage{rotating}
\usepackage{subfigure}
\usepackage{booktabs}

\title{One Perturbation Is All You Need: Universal Test-Time Defense for CLIP via Prototype-Guided Bidirectional Optimization}

\author{
    Zekun Li\textsuperscript{\rm 1,2},
    Ziqi Zhou\textsuperscript{\rm 1,2}\thanks{Ziqi Zhou is the corresponding author.},
    Yuhang Zhou\textsuperscript{\rm 3},
    Li Zheng\textsuperscript{\rm 4},
    Yufei Song\textsuperscript{\rm 5},\\
    Shangwei Guo\textsuperscript{\rm 1}, 
    Tao Xiang\textsuperscript{\rm 1}
}

\affiliations{
    \textsuperscript{\rm 1}College of Computer Science, Chongqing University\\
    \textsuperscript{\rm 2}Sichuan Engineering Technology Research Center for Data Security and Privacy Protection\\
    \textsuperscript{\rm 3} School of Computer Science and Technology, Harbin Institute of Technology\\
    \textsuperscript{\rm 4}School of Cyber Science and Engineering, Wuhan University\\
    \textsuperscript{\rm 5}School of Cyber Science and Engineering, Huazhong University of Science and Technology\\

\{zhouziqi, swguo, txiang\}@cqu.edu.cn, 
lizekun1024@163.com, 
zyh62626@gmail.com,\\
zhengli@whu.edu.cn,
yufei17@hust.edu.cn}

\begin{document}

\maketitle
\begin{abstract}
Vision-language models (VLMs) are vulnerable to adversarial attacks, highlighting the need for effective defense mechanisms. 
Recently, test-time defenses have gained attention for protecting deployed models without retraining. 
However, existing test-time defense methods primarily rely on sample-wise adaptive restoration, which introduces substantial inference overhead and limits practical deployment. 
In this work, we observe that although adversarial perturbations vary in the pixel space, they induce highly consistent directional shifts across different samples in the visual-semantic embedding space, revealing a shared directional pattern of semantic degradation. 
Motivated by this observation, we propose a novel universal test-time defense framework that counteracts adversarial perturbations via \textit{\textbf{P}rototype-guided \textbf{B}idirectional \textbf{C}ounterattack (PBC)}.
The proposed method leverages the shared adversarial shift across samples to learn a universal recovery direction that simultaneously guides adversarial examples toward robust semantic prototypes and pushes defended representations away from adversarial features, thereby enabling semantic recovery and mitigating adversarial shifts.
Extensive experiments across 13 datasets and 6 attacks demonstrate that \textit{PBC} improves robust accuracy by an average of 10.41\% over the best-performing sample-wise counterattack baseline, with gains of up to 28.48\%, while exhibiting strong cross-attack and cross-task generalization without model retraining or sample-wise optimization during inference.
\end{abstract}

\begin{links}
    \link{Code}{https://github.com/alphanull-cqu/PBC}
\end{links}
\section{Introduction}
Vision-language models (VLMs), such as CLIP~\cite{CLIP}, learn rich cross-modal representations through large-scale image-text pre-training, enabling strong zero-shot generalization and broad applicability in downstream vision tasks~\cite{zero_shot1}. However, recent studies have shown that despite its strong generalization capabilities, CLIP remains highly vulnerable to adversarial attacks~\cite{advclip, zhou2026universal,zhou2024securely,advclip,zhou2023downstream,zhou2025numbod,zhou2024darksam,zhou2025sam2}. By introducing imperceptible perturbations to the input, attackers can substantially alter model outputs, thereby posing significant security risks. Consequently, improving the adversarial robustness of CLIP has become a critical research direction in vision-language learning.

 \begin{figure}[!t]
	\centering
	\vspace{-0cm}
	\includegraphics[scale=0.395]{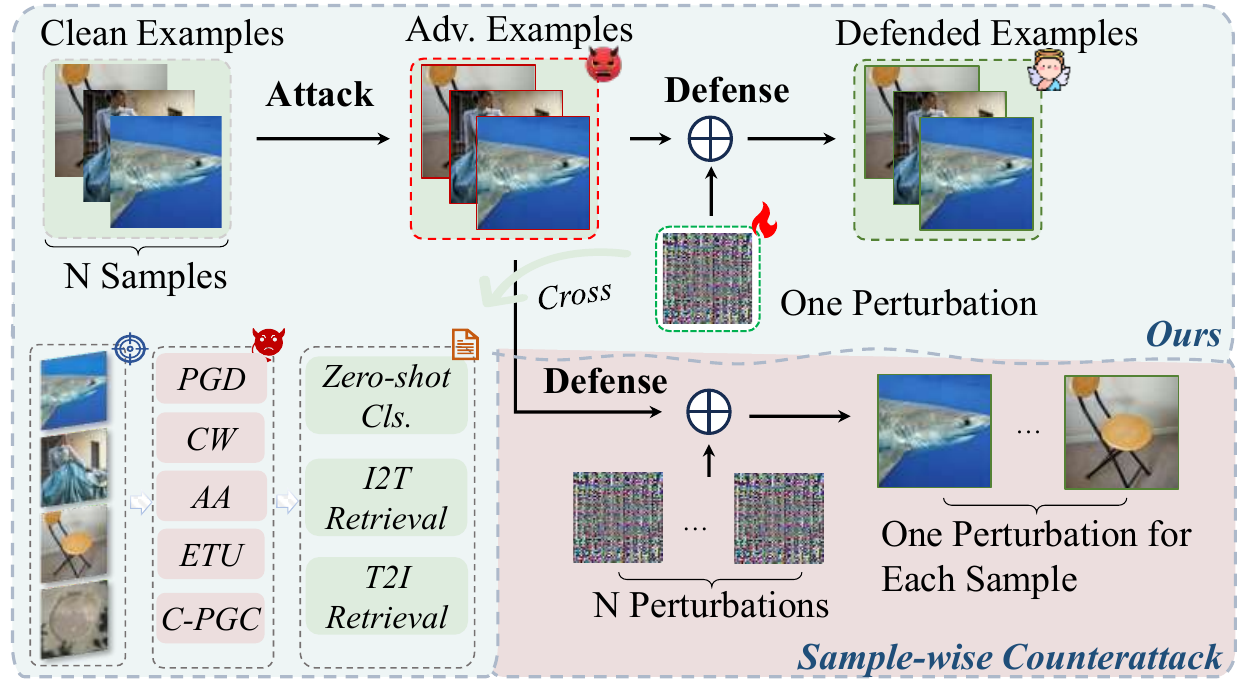}
	\vspace{-0cm}
	\caption{Comparison of the proposed cross-sample defense approach with sample-wise test-time defense methods.}
	\label{differ}
	\vspace{-0.3cm}
\end{figure}

\begin{table*}[!t]
	\centering
	\begingroup
	\setlength{\tabcolsep}{4pt}
	\resizebox{1\textwidth}{!}{%
		\begin{tabular}{@{}llccccccc@{}}
			\toprule[1.3pt]
			
			\textbf{\makecell[c]{Defense Class}} &
			\textbf{\makecell[c]{Defense Method}} &
			\textbf{\makecell[c]{No Parameter\\Update}} &
			\multicolumn{4}{c}{\textbf{\rule{0pt}{1em}Universal}} &
			\textbf{\makecell[c]{Gradient-Free \\Deployment}} &
			\textbf{\makecell[c]{Inference\\Overhead}} \\
			\cmidrule(lr){4-7}
			&
			&
			&
			\textbf{\makecell[c]{Cross-sample}} &
			\textbf{\makecell[c]{Cross-model}} &
			\textbf{\makecell[c]{Cross-attack}} &
			\textbf{\makecell[c]{Cross-task}} &
			&
			\\
			\midrule[0.7pt]
			\multirow{2}{*}{Adversarial Fine-tuning}
			& TeCoA~\cite{TeCOA}
			& \Circle & \CIRCLE & \Circle & \Circle & \Circle  & \CIRCLE & \CIRCLE \\
			& PMG-AFT~\cite{PMG}
			& \Circle& \CIRCLE& \Circle& \CIRCLE &\Circle & \CIRCLE & \CIRCLE\\
			\midrule
			\multirow{2}{*}{Prompt Tuning}
			& TAPT~\cite{TAPT}
			& \CIRCLE& \Circle& \Circle& \CIRCLE & \Circle &\Circle & \Circle \\
			& R-TPT~\cite{RTPT}
			& \CIRCLE& \Circle& \Circle& \CIRCLE &\Circle &\Circle & \Circle\\
			\midrule
			\multirow{2}{*}{Feature Purification}
			& AOM~\cite{AOM}
			& \CIRCLE& \Circle& \Circle &\CIRCLE &\Circle &\CIRCLE  & \Circle\\
			& Defend-CLIP~\cite{DefendClip}
			& \CIRCLE& \Circle& \Circle &\CIRCLE &\Circle &\CIRCLE  & \Circle\\
			\midrule

			\multirow{5}{*}{Sample-wise Counterattack}
			& Anti-Adv~\cite{Anti}
			& \CIRCLE& \Circle& \Circle &\CIRCLE &\Circle &\Circle  & \Circle\\
			& HD~\cite{HD}
			& \CIRCLE& \Circle& \Circle &\CIRCLE &\Circle &\Circle  & \Circle\\
			& TTC~\cite{TTC}
			& \CIRCLE& \Circle& \Circle &\CIRCLE &\Circle &\Circle  & \Circle\\
			& MAC~\cite{MAC}
			& \CIRCLE& \Circle& \Circle &\CIRCLE &\Circle &\Circle  & \Circle\\
			& DOC~\cite{DOC}
			& \CIRCLE& \Circle& \Circle &\CIRCLE &\Circle &\Circle  & \Circle\\
			\midrule
			\rowcolor{ourrowcolor}
			Universal Counterattack
			& \textbf{\textit{PBC (Ours)}}& \CIRCLE& \CIRCLE& \CIRCLE& \CIRCLE& \CIRCLE& \CIRCLE& \CIRCLE \\
			\bottomrule[1.3pt]
		\end{tabular}%
	}
	\endgroup
	\caption{Representative adversarial defenses for CLIP. \CIRCLE/\Circle indicates whether a method has the corresponding property.}
	\label{point}
	\vspace{-0.1cm}
\end{table*}

Early efforts to improve the robustness of CLIP relied on adversarial training~\cite{AT2} or robust fine-tuning strategies~\cite{TeCOA}. Such methods typically require large amounts of labeled data and incur substantial retraining costs~\cite{AT_freel} and may compromise the model's original zero-shot generalization capability~\cite{PMG}. To overcome these limitations, test-time defense has emerged as a promising research direction in recent years. These methods preserve the original model parameters and instead perform adaptive adjustments such as feature restoration~\cite{AOM, DefendClip}, prompt optimization~\cite{RTPT}, or input-level counterattacks~\cite{TTC, DOC, MAC} during testing. 

Existing test-time defense methods~\cite{RTPT, DBD, TTC} follow a sample-wise recovery paradigm, in which each test sample is independently optimized or restored to mitigate adversarial perturbations. This sample-wise recovery suffers from two limitations. First, since each sample requires additional forward passes, gradient computations, or feature analyses, the inference overhead grows linearly with the number of samples, limiting its practicality for large-scale deployment. Second, the recovery process relies solely on local information from individual samples, resulting in sample-specific defense signals that are difficult to generalize into robust defense patterns shared across samples, thereby \textit{limiting its effectiveness across diverse tasks and unseen attack scenarios.} 

To overcome the limitations of such sample-wise recovery methods, we revisit the underlying effect of adversarial attacks in the feature space of VLMs. 
Existing studies~\cite{TTC, DOC} generally regard adversarial perturbations as local shifts, which naturally motivates sample-wise recovery during defense. 
However, we observe that although adversarial perturbations vary substantially across samples, categories, and attacks in the pixel space, they induce consistent feature shifts in the embedding space (see Fig.~\ref{motivation}). This observation reveals that adversarial attacks induce not only sample-specific deviations but also a shared feature displacement pattern across samples, which we refer to as the Shared Adversarial Shift. This shared shift captures the intrinsic cross-sample consistency of adversarial feature shifts in VLM feature spaces.

Motivated by this insight, we propose \textit{PBC}, a plug-and-play universal test-time defense mechanism. Fig.~\ref{differ} highlights its distinction from previous methods. 
Our \textit{PBC} consists of three components: Multi-view Robust Prototype Construction, Bidirectional Universal Feature Recovery, and Orthogonal Gradient Surgery.
We first construct robust semantic prototypes through multi-view augmentation and perform adaptive aggregation based on view consistency to obtain stable recovery targets. Building upon this foundation, we devise a bidirectional optimization mechanism that simultaneously drives defended features toward clean semantic prototypes while pushing them away from adversarial representations, enabling the shared defense direction to achieve semantic recovery while counteracting the Shared Adversarial Shift across samples. To resolve the conflict between semantic recovery and perturbation suppression, we introduce gradient surgery to decouple conflicting optimization signals and enhance the stability of the learned defense direction. Ultimately, the learned defense direction is encoded into a single universal defense perturbation, enabling efficient and generalizable robustness improvements across samples, datasets, models, and attack scenarios. Tab.~\ref{point} summarizes the advantages of \textit{PBC} over existing CLIP defense paradigms.

\begin{itemize}
\item 
We reveal that adversarial attacks induce a consistent cross-sample directional shift, termed Shared Adversarial Shift, in VLM feature space.

\item We propose \textit{PBC}, a universal test-time defense framework that learns a shared defense direction, shifting test-time defense from sample-wise defense to universal defense.

\item  Extensive experiments on 13 datasets under 6 attack settings and across multiple tasks demonstrate that our method achieves outstanding defense performance using only a single learned defense perturbation.

\end{itemize}
\section{Related Work}
\subsection{Adversarial Attacks}
Adversarial attacks~\cite{li2024transferable, yu2025towards, wang2025advedm,wang2025breaking,song2025segment,song2025seg,song2026erosion,yan2026vfacamou,lu2026pretrain} manipulate model predictions by injecting carefully crafted perturbations into input samples, threatening the reliability of deep learning models.
With the emergence of VLMs, adversarial attacks have been extended to cross-modal representation learning, revealing the vulnerability of VLMs under adversarial perturbations. For example, AdvCLIP~\cite{advclip} proposes a downstream-agnostic patch attack while ETU~\cite{ETU} and C-PGC~\cite{cpgc} investigate optimization-based and generation-based strategies for universal adversarial attacks. The diversity of these attack paradigms underscores the need for defenses with strong cross-attack transferability.

\subsection{Adversarial Defense}
Adversarial defenses aim to improve model robustness against adversarial attacks. Adversarial training~\cite{AT2} enhances model robustness by incorporating adversarial examples during training, but often introduces training costs and may impair generalization ability~\cite{AT_freel,PMG}. Alternatively, test-time defenses for vision-language models~\cite{TTC,DBD} improve VLM robustness during inference without modifying model parameters, while preserving zero-shot generalization. TAPT~\cite{TAPT} and R-TPT~\cite{RTPT} employ test-time prompt tuning, which may compromise prompt interpretability. Another line of research focuses on feature restoration. Unlike tuning-based approaches, these tuning-free methods restore adversarial representations by optimizing counterattack perturbations during inference. For instance, HD~\cite{HD}, TTC~\cite{TTC}, MAC~\cite{MAC}, and DOC~\cite{DOC} explore restoration strategies, including loss maximization, multi-view aggregation, and orthogonal optimization. However, these methods still require sample-specific restoration, introducing inference overhead and limiting the exploitation of shared defense knowledge across samples.

\section{Methodology}
\subsection{Problem Formulation}
Given a clean image \(x_i \in \mathcal{D}\), an attacker generates an adversarial example \(x_i^{adv}=x_i+\delta_i^{atk}\), where \(\|\delta_i^{atk}\|_p\leq\epsilon^{atk}\). We generate adversarial examples using an undefended source VLM and subsequently apply the universal PBC perturbation for defense evaluation. PBC is not involved in attack optimization.

\subsubsection{Universal Test-time Counterattack.}
To overcome sample-wise recovery, we learn a universal defensive perturbation \(\delta^{udp}\) over the data distribution:

\[
\delta^{udp} =
\arg\min_{\|\delta\|_p\leq\epsilon^{udp}}
\mathbb{E}_{x_i\sim\mathcal{D}}
\left[
\mathcal{J}\left(
\mathcal{F}(x_i^{adv}),
\mathcal{F}(x_i^{adv}+\delta),
p_i
\right)
\right],
\]

where \(\mathcal{F}\) denotes the frozen CLIP visual encoder, \(p_i\) is the robust semantic prototype defined in Eq.~\ref{eq:3-4-4}, and \(\mathcal{J}\) is the optimization loss. Unlike sample-wise optimization, this objective learns a shared perturbation across the data distribution, eliminating individual test-time optimization. Detailed formulations are provided in Appendix~\ref{A1}.

\subsection{Key Challenges and Intuitions}
Existing test-time defenses for CLIP typically restore each input independently. In contrast, we seek a universal defense perturbation that generalizes across samples, unseen datasets, and attacks. Our key observation is that adversarial attacks induce consistent cross-sample shifts in the embedding space, revealing a shared defense direction that can be exploited for universal perturbation learning. However, achieving this goal poses two challenges:

\begin{figure}[!t]
\setlength{\abovecaptionskip}{4pt}
\centering
\subfigure[STL10-CW]{
    \includegraphics[width=0.21\textwidth]{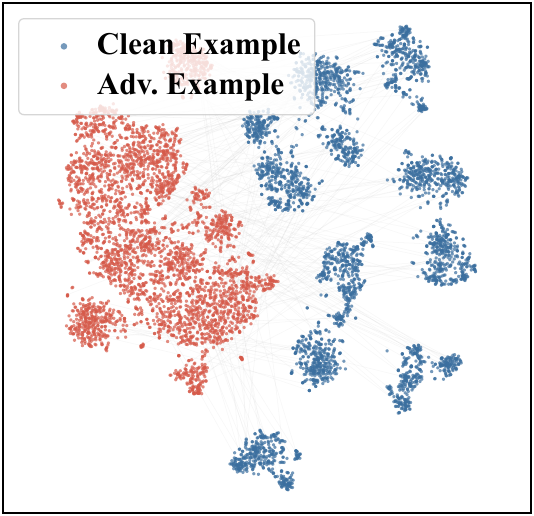}
}
\subfigure[STL10-PGD]{
    \includegraphics[width=0.21\textwidth]{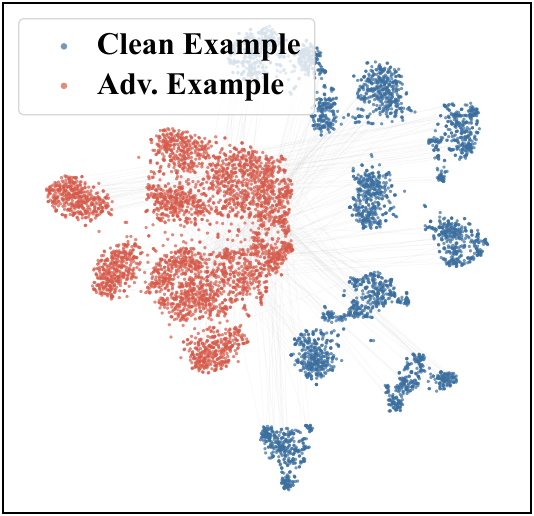}
}
\subfigure[Caltech101-CW]{
    \includegraphics[width=0.21\textwidth]{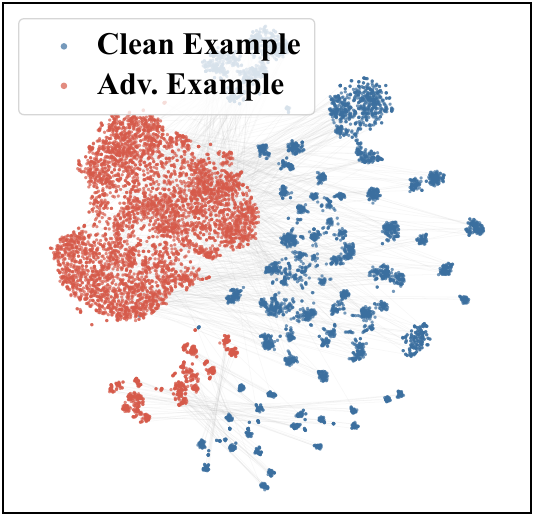}
}
\subfigure[Caltech101-PGD]{
    \includegraphics[width=0.21\textwidth]{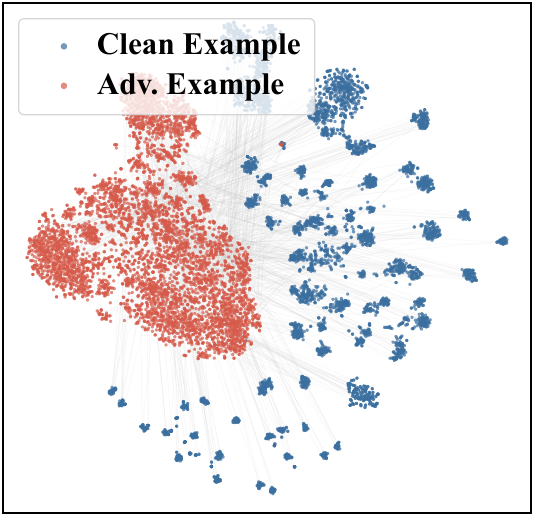}
}
\caption{t-SNE visualization of Shared Adversarial Shift in CLIP feature space across datasets and attacks.}

\label{motivation}
\vspace{-0.1cm}
\end{figure}
\subsubsection{Challenge 1: How to learn a universal defense perturbation with cross-dataset transferability.}
When shifting from sample-wise recovery to universal perturbation learning, a key challenge lies in learning a single sample-agnostic defense direction that remains stable across diverse images, categories, and datasets. This shifts the problem toward the transferability of universal adversarial perturbations (UAPs). Existing studies on UAPs have shown that such perturbations can generalize across a range of samples and tasks. However, UAPs optimized on a single data distribution may overfit dataset-specific statistics and attack patterns, resulting in limited cross-dataset transferability and insufficient semantic coverage~\cite{ETU}. This phenomenon suggests that improving the cross-dataset transferability of universal defense perturbations critically depends on breaking their reliance on specific data distribution patterns.

Based on this observation, we introduce input diversity to alleviate distribution-specific overfitting. Specifically, multi-view augmentation enriches semantic variations and reduces reliance on dataset-specific patterns. Furthermore, a prototype-based mechanism aggregates diverse inputs to preserve cross-sample semantic consistency, providing a stable anchor for learning transferable defense perturbations.

 \begin{figure*}[t]
    \centering
    \includegraphics[scale=0.52]{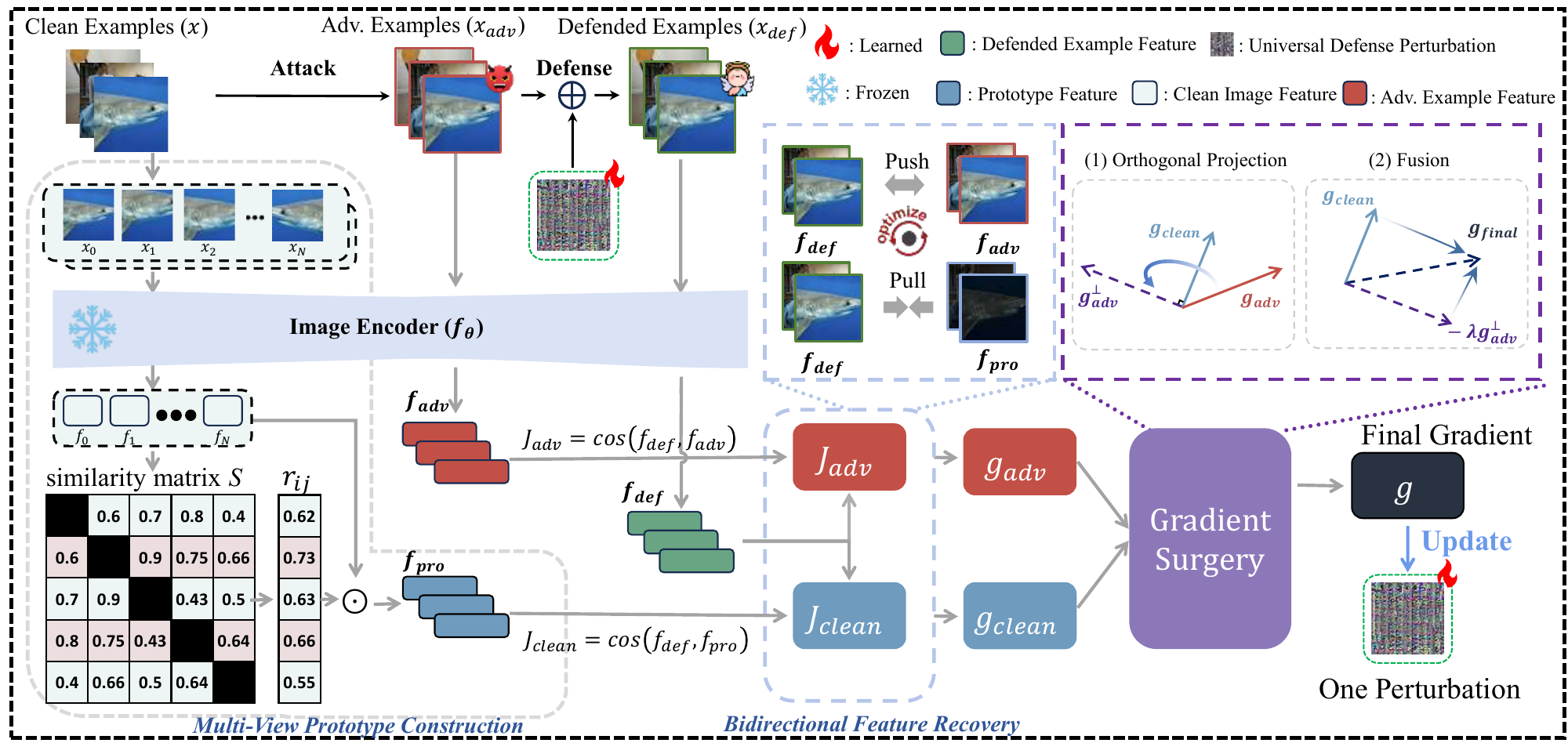}
    \caption{Overview of \textit{PBC}. The framework first constructs robust semantic prototypes through multi-view feature aggregation, then performs bidirectional feature recovery, and finally updates the universal defensive perturbation via gradient surgery.
    }
    \label{pipeline}
    \vspace{-0.1cm}
\end{figure*}
\subsubsection{Challenge 2: How to learn a shared and stable defense direction under semantic heterogeneity.}
Learning a shared defense direction is challenging due to diverse clean semantics across samples. A single restoration objective may provide insufficient guidance for heterogeneous instances. To address this issue, we formulate $\delta^{udp}$ learning as a bidirectional recovery process. As illustrated in Fig.~\ref{motivation}, adversarial attacks induce a Shared Adversarial Shift across different samples in the embedding space, revealing a shared degradation pattern beyond sample-wise perturbations. This phenomenon consistently appears across datasets and attack methods, indicating that the Shared Adversarial Shift is a general characteristic of adversarial effects in VLM feature spaces. Unlike diverse clean semantics, this Shared Adversarial Shift provides a unified recovery reference. Therefore, the defense perturbation is optimized to not only pull adversarial features toward clean semantic representations but also push them away from the Shared Adversarial Shift. By jointly optimizing these two objectives, $\delta^{udp}$ recovers robust semantics while mitigating attack-induced semantic degradation.

However, jointly optimizing these objectives may introduce conflicting directions. To address this issue, we further adopt a gradient surgery strategy to suppress conflicting components and preserve recovery-related optimization signals, enabling $\delta^{udp}$ to learn a stable shared defense direction.

\subsection{Overview of \textit{PBC}}
The overall framework of \textit{PBC} is illustrated in Fig.~\ref{pipeline}. It consists of three components: multi-view robust prototype construction, bidirectional universal feature restoration, and orthogonal gradient surgery. First, multi-view robust prototype construction establishes robust semantic prototypes as semantic anchors. Second, bidirectional universal feature restoration learns $\delta^{udp}$ to recover semantic representations and suppress adversarial shifts. Finally, orthogonal gradient surgery mitigates gradient conflicts for stable optimization.


\subsubsection{Multi-view Robust Prototype Construction.}
\label{s3.4}
To learn a stable shared recovery direction, we construct robust semantic prototypes to capture reliable semantic information while suppressing sample-wise noise and bias. 
Specifically, we generate multiple semantic-preserving views of each image $x_i$ through transformations $\mathcal{T} = \{\mathcal{T}_j\}_{j=1}^v$, including spatial transformations, noise injection, filtering, and compression-based transformations.
The augmented samples are denoted as $x_{ij} = \mathcal{T}_j(x_i)$, where $x_{ij}$ denotes the $j$-th augmented view. Subsequently, we extract features using a visual encoder $\mathcal{F}(\cdot)$ and extract normalized features
$
f_{ij} = \frac{\mathcal{F}(x_{ij})}{\left\| \mathcal{F}(x_{ij}) \right\|_2},
$
where $f_{ij}$ denotes the normalized feature of the $j$-th view. We then measure the reliability of each view based on cross-view consistency. The reliability of the $j$-th view is defined as its average similarity to all other views:

\begin{equation}
\label{eq:3-4-3}
r_{ij} = \frac{1}{v-1} \sum_{k \neq j} f_{ij}^{\top} f_{ik},
\end{equation}
where $r_{ij}$ denotes the semantic consistency score of the $j$-th view for sample $x_i$, reflecting its alignment with the semantic structure. Finally, we obtain robust semantic prototypes via consistency-weighted aggregation and normalization:

\begin{equation}
\label{eq:3-4-4}
p_{i} = \frac{\sum_{j=1}^{v} r_{ij} f_{ij}}{\left\| \sum_{j=1}^{v} r_{ij} f_{ij} \right\|_2},
\end{equation}
where $p_i$ denotes the robust semantic prototype of sample $x_i$, which captures the cross-view stable semantic center.

 \begin{figure}[!t]
    \centering
    \includegraphics[scale=0.37]{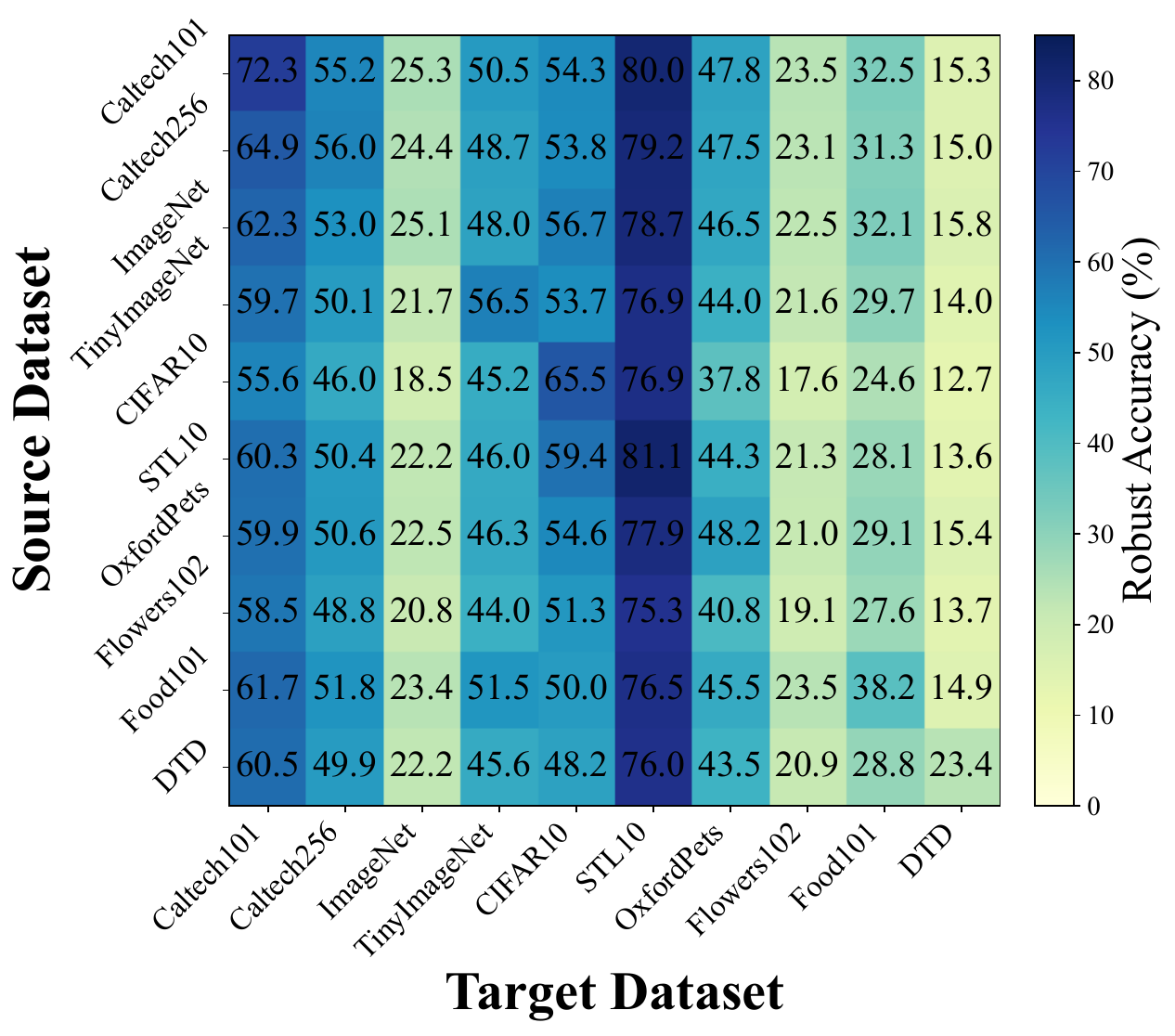}
     \vspace{-2mm}
    \caption{Cross-dataset transferability of the proposed universal defense perturbation with CLIP-ViT-B/32. Robust accuracy is reported when the defense perturbation is learned from different source datasets and evaluated on various target datasets under PGD-10 attack ($\epsilon=4/255$).}
    \label{hot}
    \vspace{-0.1cm}
\end{figure}

\subsubsection{Bidirectional Universal Feature Recovery.}
\label{s3.5}
Based on the Shared Adversarial Shift discussed in \textit{Challenge 2}, 
we hypothesize that adversarial examples exhibit a shared restoration tendency
in feature space. Therefore, instead of learning perturbations independently
for each sample, we optimize a cross-sample shared universal defensive
perturbation $\delta^{udp}$ over a batch of clean-adversarial pairs
$\{x_i,x_i^{adv}\}_{i=1}^{B}$ generated according to the adversarial
formulation above. This optimization counteracts the Shared Adversarial Shift and restores degraded semantic representations.

To guide recovered features toward the correct semantic space, we leverage robust semantic prototypes as supervision signals and define the semantic attraction loss as follows:

\begin{equation}
\label{eq:3-5-2}
\mathcal{J}_{clean} =  \mathbb{E}_{x_i \sim \mathcal{D}} \left[ \left\langle \hat{\mathcal{F}}(x_i^{adv} + \delta^{udp}), p_i \right\rangle \right],
\end{equation}
where $\langle \cdot,\cdot \rangle$ denotes the cosine similarity between  normalized features, $\hat {\mathcal{F}}(\cdot)$ denotes the $L_2$-normalized feature extracted by $\mathcal{F}(\cdot)$. $\mathbb{E}_{x_i\sim\mathcal{D}}$ represents the expectation over the data distribution. This objective encourages recovered features to approach robust semantic prototypes, reducing attack-induced semantic shifts. However, semantic recovery alone cannot fully eliminate adversarial influence, as recovered features may still remain close to adversarial representations. Therefore, we introduce an adversarial repulsion loss to push defended features away from adversarial representations:

\begin{equation}
\label{eq:3-5-3}
\mathcal{J}_{adv} =  \mathbb{E}_{x_i^{adv} \sim \mathcal{D}} \left[ \left\langle \hat{\mathcal{F}}(x_i^{adv} + \delta^{udp}), \hat{\mathcal{F}}(x_i^{adv}) \right\rangle \right].
\end{equation}
Minimizing this term encourages the defended features to reduce their similarity to adversarial representations, thereby mitigating the impact of the Shared Adversarial Shift.

Since $\delta^{udp}$ is shared across all samples and its gradient is accumulated over a batch of diverse examples, this optimization process forces $\delta^{udp}$ to capture a shared defense direction that is consistently present across semantic contents and attack patterns, rather than memorizing sample-wise restoration trajectories. Although the above bi-objective optimization jointly enables semantic restoration and adversarial suppression, the gradients of $\mathcal{J}_{clean}$ and $ \mathcal{J}_{adv}$ may partially overlap or even conflict. To address this issue, the next section introduces an orthogonal gradient surgery mechanism to eliminate redundant gradient interference and further improve the stability of the shared defense direction.

\begin{figure}[!t]
    \centering
    \includegraphics[scale=0.2]{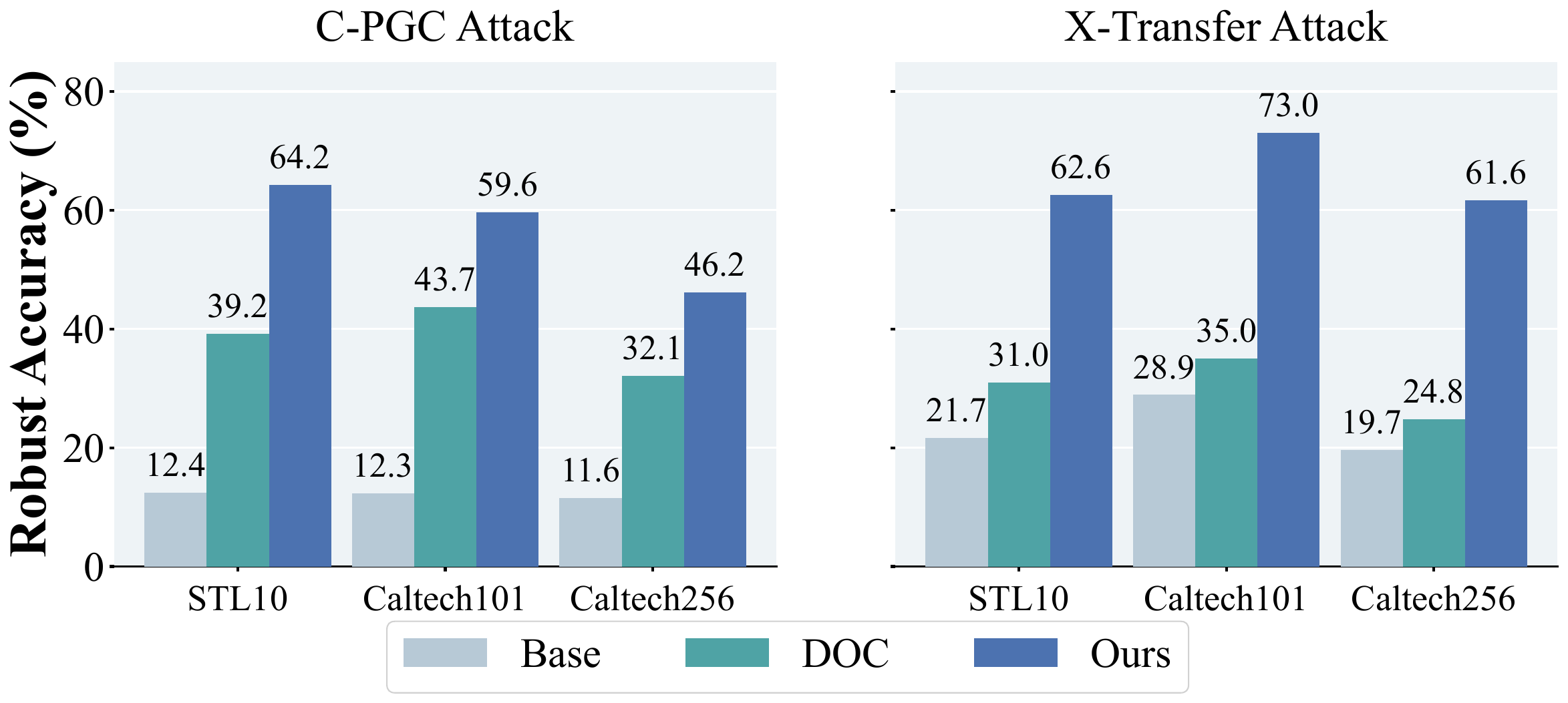}
    \caption{Robust accuracy of CLIP zero-shot classification under generative and universal adversarial attacks.}
    \label{GAN_UAP}
    \vspace{-0.1cm}
\end{figure}

\subsubsection{Orthogonal Gradient Surgery.}
\label{s3.6}
Directly optimizing the semantic recovery and adversarial suppression objectives may introduce gradient conflicts, leading to unstable optimization. Since semantic recovery is the primary objective, we preserve its gradient direction while removing conflicting components from the adversarial gradient.

We first compute the gradients of the two objectives with respect to the universal defense perturbation:
\begin{equation}
\label{eq:3-6-1}
g_{clean}=\nabla_{\delta^{udp}}\mathcal{J}_{clean}, \qquad
g_{adv}=\nabla_{\delta^{udp}}\mathcal{J}_{adv}.
\end{equation}
The adversarial gradient is decomposed by removing its component aligned with the semantic recovery direction:
\begin{equation}
\label{eq:3-6-2}
g_{adv}^{\perp}
=
g_{adv}
-
\frac{\langle g_{adv},g_{clean}\rangle}
{\|g_{clean}\|_2^2}
g_{clean}.
\end{equation}
The final optimization direction combines the semantic recovery gradient with the orthogonal adversarial component:
\begin{equation}
\label{eq:3-6-3}
g_{final}=g_{clean}-\lambda g_{adv}^{\perp},
\end{equation}
where $\lambda$ controls the strength of adversarial suppression. By removing the component of the adversarial gradient aligned with the semantic recovery gradient, this approach maintains semantic recovery as the dominant optimization objective while introducing complementary adversarial discrimination, thereby yielding a stable shared defense direction.

\begin{table*}[t]
	
	\setlength{\abovecaptionskip}{4pt}
	\centering
	\renewcommand{\arraystretch}{0.8}
	
	\scalebox{0.69}{
		\begin{tabular}{lll*{11}{c}}
			
			\toprule
			
			\multirow{2}{*}{Defense Class}
			&
			\multirow{2}{*}{Method}
			&
			\multirow{2}{*}{Metric}
			&
			\multicolumn{11}{c}{Dataset}
			\\
			
			\cmidrule(lr){4-14}
			
			&
			&
			&Caltech101&Caltech256&ImageNet&TinyImageNet&CIFAR10&CIFAR100&STL10&OxfordPets&Food101&DTD&Avg.
			\\
			
			\midrule
			
			\multirow{2}{*}{Baseline}
			&
			\multirow{2}{*}{CLIP}
			
			&Acc.
			
			&85.69 & \textbf{82.02} & \textbf{59.75} & \textbf{81.91} & \textbf{85.06} & \textbf{57.22} & \textbf{96.40} & 87.38 & \textbf{83.84} & \textbf{40.43} &\textbf{75.97}
			\\
			&&Rob.

			&0.60 & 0.12 & 0.00 & 0.03 & 0.00 & 0.00 & 0.04 & 0.00 & 0.00 & 0.11 &0.09
			\\
			
			\midrule
			
			\multirow{8}{*}{\parbox[c]{1.9cm}{\centering Sample-wise}}
			&
			\multirow{2}{*}{Anti}
			&
			Acc.
			&
			83.99 & 79.40 & 54.29 & 52.62 & 83.44 & 53.96 & 95.47 & 80.53 & 75.95 & 38.55 &69.82
			\\
			&
			&
			Rob.
			&
			3.14 & 1.44 & 0.15 & 0.09 & 0.32 & 0.22 & 2.25 & 0.10 & 0.07 & 0.37 &0.81
			\\
			
			\cmidrule(lr){2-14}
			
			&
			\multirow{2}{*}{HD}
			&
			Acc.
			&
			82.33 & 79.12 & 54.54 & 51.07 & 78.23 & 52.86 & 89.50 & 80.91 & 80.30 & 34.89 &68.38
			\\
			&
			&
			Rob.
			&
			1.62 & 0.55 & 0.04 & 0.01 & 1.82 & 0.96 & 3.80 & 0.00 & 0.64 & 0.16 &0.96
			\\
			
			\cmidrule(lr){2-14}
			
			&
			\multirow{2}{*}{TTC}
			&
			Acc.
			&86.06 & 76.26 & 30.75 & 79.88 & 81.06 & 56.04 & 95.85 & 53.86 & 79.52 & 35.53 &67.48
			\\
			&
			&Rob.
			&34.11 & 25.21 & 12.12 & 29.33 & 30.30 & 9.48 & 52.44 & 23.96 & 17.93 & 13.51 &24.84
			\\
			
			\cmidrule(lr){2-14}
			
			&
			\multirow{2}{*}{MAC}
			&
			Acc.
			&85.81 & 81.49 & 58.92 & 81.34 & 83.87 & 56.79 & 96.10 & \textbf{87.74} & 83.04 & 39.31 &75.44
			\\
			&
			&Rob.
			&57.04 & 52.13 & \textbf{28.61} & 35.52 & 35.56 & 18.07 & 72.96 & 39.93 & \textbf{39.99} & 18.14 &39.80
			\\
			
			\cmidrule(lr){2-14}
			
			&
			\multirow{2}{*}{DOC}
			&Acc.
			&\textbf{86.52} & 79.59 & 43.25 & 79.97 & 81.77 & 56.05 & 95.91 & 75.80 & 82.84 & 37.07 &71.88
			\\
			&
			&Rob.
			&51.12 & 42.69 & 24.63 & 38.87 & 36.97 & 14.76 & 69.56 & 46.80 & 34.11 & 20.00 &37.95
			\\
			
			\midrule
			
			\multirow{2}{*}{\parbox[c]{2.2cm}{\centering Cross-sample}}
			&\multirow{2}{*}{\textit{PBC}}
			
			&Acc.
			&85.03 & 76.23 & 50.24 & 73.75 & 76.16 & 48.96 & 92.66 & 81.63 & 69.44 & 36.91 &69.10
			\\
			&&Rob.
			&\textbf{72.27}&\textbf{56.00}&25.14&\textbf{56.45}&\textbf{65.45}&\textbf{35.99}&\textbf{81.10}&\textbf{48.21}&38.21&\textbf{23.35} &\textbf{50.21}
			\\
			
			\toprule
			
		\end{tabular}
	}
	\caption{Evaluation of test-time defense methods on 10 fine-grained recognition datasets using CLIP-ViT-B/32. Clean accuracy (Acc.), robust accuracy under PGD-10 attack with $\epsilon=4/255$ (Rob.). The best results are highlighted in bold.}
	\label{tab2}
	\vspace{-0.1cm}
\end{table*}

\begin{table*}[t]
	\setlength{\abovecaptionskip}{4pt}
	\centering
	\renewcommand{\arraystretch}{0.72}
	
	\scalebox{0.78}{
		\begin{tabular}{lc*{10}{c}}
			\toprule
			
			\multirow{2}{*}{Attack}
			&
			\multirow{2}{*}{Method}
			&
			\multicolumn{9}{c}{Dataset}
			\\
			
			\cmidrule(lr){3-11}
			
			&
			&Caltech101&Caltech256&ImageNet&TinyImageNet&CIFAR10&CIFAR100&STL10&OxfordPets&DTD&Avg.
			\\
			\midrule
			
			\multirow{5}{*}{CW}
			
			&CLIP
			&2.77&0.07&0.00&0.01&0.01&0.00&0.04&0.00&0.05&0.33
			\\
			
			&TTC
			&32.64&23.30&10.68&28.48&30.46&8.50&52.38&22.57&12.77&24.64
			\\
			
			&MAC
			&56.78&50.55&27.12&34.90&34.99&17.39&73.34&38.95&17.82&39.09
			\\
			
			&DOC
			&49.52&40.03&22.51&36.44&36.83&12.62&69.05&44.32&18.62&36.66
			\\
			
			&\textit{PBC}
			&\textbf{72.92}&\textbf{56.58}&\textbf{27.95}&\textbf{56.82}&\textbf{67.25}&\textbf{34.60}&\textbf{81.45}&\textbf{46.63}&\textbf{22.77}&\textbf{51.89}
			\\
			
			\midrule
			
			\multirow{5}{*}{AutoAttack}
			
			&CLIP
			&0.23&0.01&0.00&0.00&0.00&0.00&0.00&0.00&0.00&0.03
			\\
			
			&TTC
			&33.76&24.39&12.44&28.75&27.84&13.79&49.06&25.13&12.55&25.30
			\\
			
			&MAC
			&56.57&51.32&30.30&35.72&35.79&20.40&72.55&40.69&19.73&40.34
			\\
			
			&DOC
			&48.83&39.79&23.15&36.55&33.82&18.26&63.84&45.16&16.22&36.18
			\\
			
			&\textit{PBC}
			&\textbf{72.43}&\textbf{55.46}&\textbf{30.91}&\textbf{57.06}&\textbf{64.52}&\textbf{37.14}&\textbf{79.08}&\textbf{46.03}&\textbf{26.28}&\textbf{52.10}
			\\
			\bottomrule
	\end{tabular}}
	\caption{Evaluation of robust accuracy (Rob.) of test-time defense methods under diverse attack scenarios, including CW and AutoAttack, evaluated on nine fine-grained recognition datasets.}
	\label{tab4}
	\vspace{-0.1cm}
\end{table*}

\section{Experiments}
\subsection{Experimental Setup}
\subsubsection{Datasets.}

Classification benchmarks comprise Caltech101~\cite{caltech101}, Caltech256~\cite{caltech256}, OxfordPets~\cite{pet}, CIFAR10/100~\cite{cifar}, STL10~\cite{STL10}, ImageNet~\cite{imagenet}, TinyImageNet~\cite{tiny}, Flowers102~\cite{flower}, Food101~\cite{food}, and DTD~\cite{dtd}. Cross-task generalization is further evaluated on Flickr30K~\cite{flickr30k} and MSCOCO~\cite{MSCOCO} for image-text retrieval.

\subsubsection{Baselines for Comparison.}
Since existing works focus on sample-wise test-time defense, we compare \textit{PBC} with representative sample-wise counterattack methods---Hedge Defense~(HD)~\cite{HD}, Anti-Adv~\cite{Anti}, TTC~\cite{TTC}, MAC~\cite{MAC}, and DOC~\cite{DOC}---using their original protocols and hyperparameters.

\subsubsection{Implementation Details.}
We evaluate cross-attack robustness under six representative white-box attacks, including image-based attacks (PGD, CW, and AutoAttack), generative attacks (C-PGC~\cite{cpgc}), and universal adversarial attacks (ETU~\cite{ETU} and X-Transfer~\cite{xtransfer}). Conventional image-based attacks use an $L_{\infty}$ perturbation budget of $\epsilon_{atk}=4/255$, while VLM-specific attacks use $\epsilon_{atk}=12/255$. Further implementation details are provided in Appendix~\ref{A2}.

\begin{table*}[t]
	\setlength{\abovecaptionskip}{4pt}
	\centering
	
	\scalebox{0.87}{

		\begin{tabular}{lcccccccccccccc}
			\toprule
			\multicolumn{8}{c}{Flickr30K}
			&
			\multicolumn{7}{c}{MSCOCO}
			\\
			
			\cmidrule{1-8}\cmidrule{9-15}
			
			Attack Method
			&
			\multicolumn{3}{c}{Image-to-Text}
			&
			\multicolumn{3}{c}{Text-to-Image}
			&
			Avg
			&
			\multicolumn{3}{c}{Image-to-Text}
			&
			\multicolumn{3}{c}{Text-to-Image}
			&
			Avg
			\\
			
			\cmidrule{2-4}\cmidrule{5-7}
			\cmidrule{9-11}\cmidrule{12-14}
			
			&
			R@1&R@5&R@10
			&
			R@1&R@5&R@10
			&
			&
			R@1&R@5&R@10
			&
			R@1&R@5&R@10
			&
			\\
			
			\midrule
			
			Base
			&81.50&96.30&98.40
			&62.08&85.60&91.74
			&85.94
			&52.42&76.46&84.42
			&33.03&58.16&68.83
			&62.22
			\\
			
			Base$^\dagger$
			&78.10&93.80&96.90
			&58.68&83.02&89.64
			&83.36
			&45.56&69.82&79.14
			&30.68&54.89&65.80
			&57.65
			\\

			ETU
			&10.40&21.00&26.70
			&6.30&11.88&14.84
			&15.19
			&4.22&9.32&12.94
			&3.56&6.86&9.12
			&7.67
			\\
			
			ETU$^\dagger$
			&67.30&85.90&90.40
			&50.40&75.10&82.50
			&75.27
			&33.58&56.12&65.84
			&23.15&44.03&54.67
			&46.23
			\\
			
			C-PGC
			&15.40&30.40&37.80
			&10.24&23.32&31.58
			&24.79
			&4.42&10.94&15.64
			&3.83&10.04&14.40
			&9.88
			\\
			
			C-PGC$^\dagger$
			&48.90&72.50&81.40
			&32.10&53.66&63.82
			&58.73
			&20.30&38.86&49.02
			&13.16&27.28&35.71
			&30.72
			\\

			\midrule
			\rowcolor{cyan!10}
			$\blacktriangle$ Gain
			&
			56.90&64.90&63.70
			&
			44.10&63.22&67.66
			&
			60.08
			&
			29.36&46.80&52.90
			&
			19.59&37.17&45.55
			&
			38.56
			\\
			\bottomrule
			
		\end{tabular}
	}
	\caption{Robustness evaluation of \textit{PBC} under vision-language retrieval tasks against diverse attacks. The universal defense perturbations are generated on ImageNet with CLIP-ViT-B/32 and evaluated on CLIP-ViT-B/16. $\dagger$ denotes applying \textit{PBC} defense, and $\blacktriangle$ indicates the maximum recovery gain among different attacks. Recall@K (\%) is reported.}
	\label{tab5}
	\vspace{-0.1cm}
\end{table*}

\subsection{Universal Defense Effectiveness}
In Tab.~\ref{tab2}, we compare \textit{PBC} with state-of-the-art (SOTA) sample-wise recovery-based defenses on 10 fine-grained recognition datasets. \textit{PBC} achieves an average robust accuracy of 50.21\%, outperforming the strongest counterattack baseline by 10.41\% on average and up to 28.48\%. These results demonstrate that a single universal defense perturbation can provide strong and consistent robustness improvements without per-sample optimization at inference. Moreover, under identical settings, PBC achieves 20 ms/sample inference, compared with 166 ms for MAC and 33 ms for DOC.

\subsection{Cross-Dataset Transferable Defense}
To further evaluate the cross-dataset defense transferability of \textit{PBC}, we conduct cross-dataset experiments. Specifically, we learn a universal defense perturbation on a source dataset and transfer it to unseen target datasets for defense evaluation. The experimental results are presented in Fig.~\ref{hot}. It can be observed that \textit{PBC} maintains stable defense performance across different source--target dataset combinations, achieving up to 80.01\% improvement in robust accuracy. The results demonstrate that the learned universal defense perturbation does not rely on dataset-specific patterns. Instead, it captures the Shared Adversarial Shift across different datasets, enabling effective generalization to unseen target datasets.

\subsection{Generalization under Diverse Attack Scenarios}
\subsubsection{Cross-Attack Defense Generalization.}
To further evaluate the generalization capability of \textit{PBC} under diverse attack scenarios, we first conduct cross-attack defense experiments. In this setting, only a single universal defense perturbation is learned for each dataset and directly applied to adversarial examples generated by different attack algorithms for defense evaluation. The experimental results are shown in Table~\ref{tab4}. It can be observed that \textit{PBC} consistently achieves superior defense performance over existing SOTA methods under different attack settings across the 9 datasets. Specifically, under the CW attack scenario, \textit{PBC} achieves an average robust accuracy of 51.89\%, improving upon the best-performing baseline by 12.80 percentage points. Moreover, under the stronger AutoAttack setting, \textit{PBC} still obtains an average robust accuracy of 52.10\%, surpassing the SOTA method by 11.76 percentage points. Fig.~\ref{GAN_UAP} further evaluates \textit{PBC} against the recent generative attack C-PGC and the universal adversarial attack X-Transfer. Compared with DOC, \textit{PBC} achieves significant robust accuracy gains with only a single universal defense perturbation, demonstrating superior cross-attack generalization over sample-wise counterattack methods.

\begin{figure}[t]\centering
	\subfigure[OxfordPets]{\includegraphics[scale=0.46]{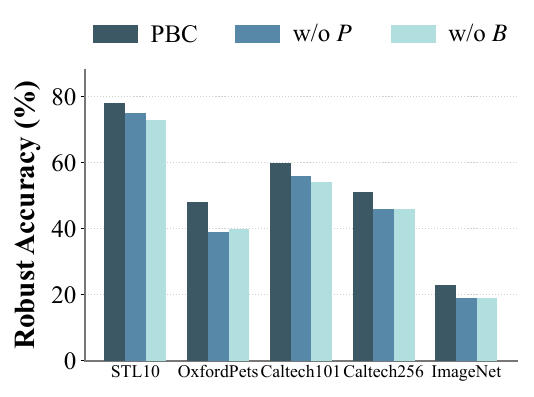}}
	\subfigure[ImageNet]{\includegraphics[scale=0.46]{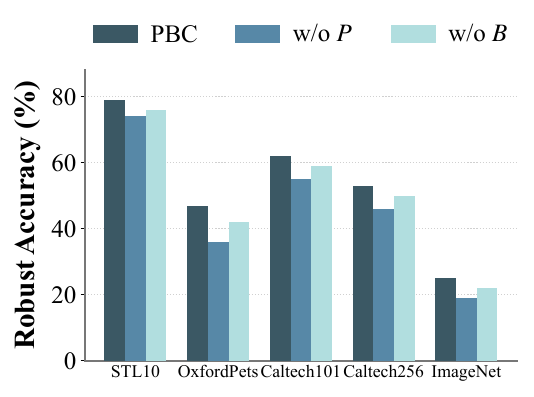}}
	\caption{Ablation study of \textit{PBC}. Effects of different components on robust accuracy and transferability.}
	\label{fig6}
	\vspace{-0.1cm}
\end{figure}
\subsubsection{Cross-Task Defense Generalization.}
To further evaluate the generalization capability of \textit{PBC} across different tasks, we conduct cross-task defense experiments. Specifically, the defense perturbation is optimized solely on ImageNet classification data, without access to the data or task information of the target retrieval tasks, and then directly transferred to image-text retrieval scenarios for defense evaluation. As shown in Table~\ref{tab5}, \textit{PBC} effectively defends against both optimization-based attacks (ETU) and generation-based attacks (C-PGC). On the Flickr30K text retrieval task, under the ETU attack, \textit{PBC} improves the robust R@1 from 10.40\% to 67.30\%. Even against the C-PGC attack, \textit{PBC} still achieves a 33.5\% improvement in robustness. Moreover, \textit{PBC} only causes an average decrease of 2.58\% in clean retrieval accuracy, demonstrating a favorable trade-off between robustness improvement and performance preservation. Similar improvements are also observed on the MSCOCO dataset, further validating the stability of \textit{PBC}. 
\subsubsection{Attack-Strength Generalization.}
\begin{figure}[t]\centering
    \subfigure[STL10]{\includegraphics[scale=0.14]{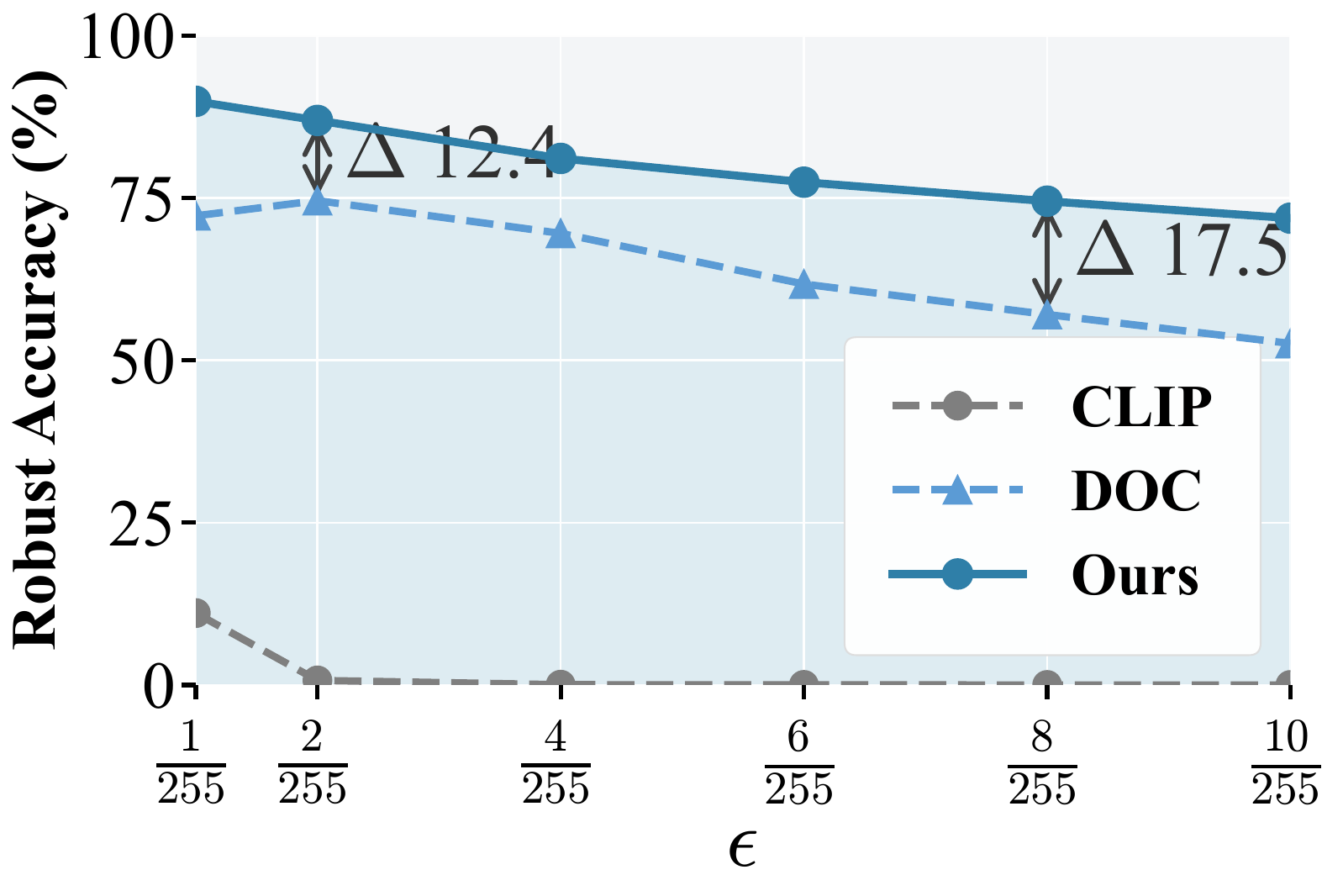}}
    \subfigure[Caltech101]{\includegraphics[scale=0.14]{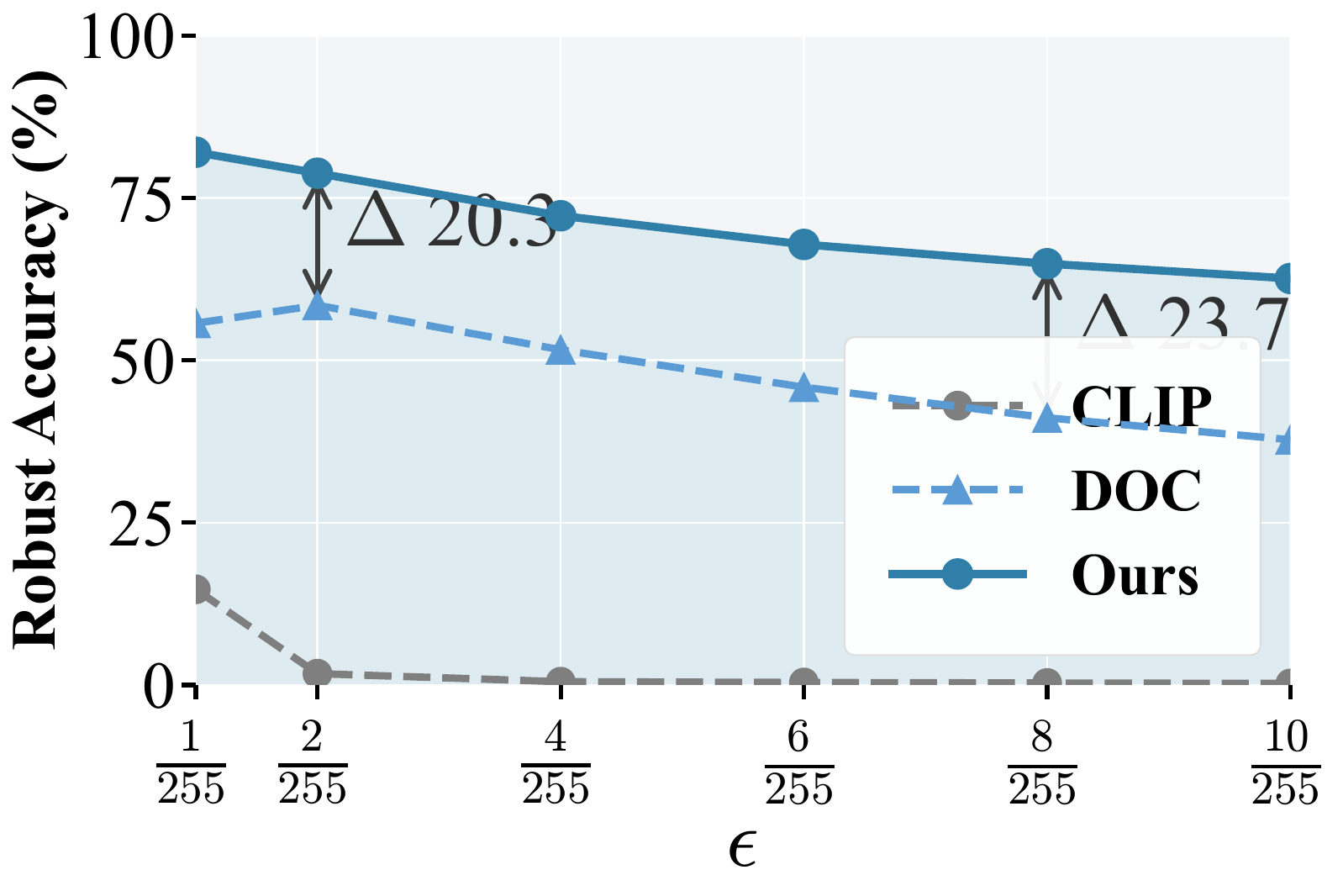}}
    \caption{Robust accuracy under varying attack budgets $\epsilon$.}
    \label{fig7}
    \vspace{-0.1cm}
\end{figure}

We further evaluate the adversarial robustness of \textit{PBC} under different attack budgets. As shown in Fig.~\ref{fig7}, although the attack strength gradually increases, \textit{PBC} maintains high robust accuracy, demonstrating robustness under different perturbation budgets.

\begin{figure}[t]\centering
    \subfigure{\includegraphics[scale=0.53]{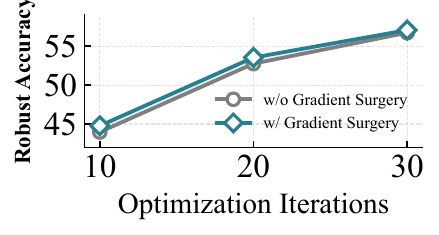}}
    \subfigure{\includegraphics[scale=0.53]{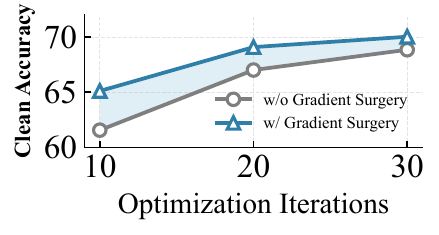}}
    \caption{Effect of gradient surgery on clean and robust accuracy.}
    \label{fig8}
    \vspace{-0.1cm}
\end{figure}

\subsection{Ablation Studies}
We further assess each key component of \textit{PBC} through ablation studies. As shown in Fig.~\ref{fig6}, both prototype guidance and bidirectional optimization consistently improve defense performance and cross-dataset transferability, confirming their complementary roles in learning a shared defense direction. Fig.~\ref{fig8} presents the optimization effect of gradient surgery. By alleviating conflicting gradients, it improves clean accuracy while maintaining robustness.

\section{Conclusions, Limitations, and Broader Impact}
In this paper, we reveal a cross-sample Shared Adversarial Shift in the feature space of VLMs. Based on this observation, we propose \textit{PBC}, a universal test-time defensive framework that improves robustness against diverse attacks without modifying model parameters or introducing per-sample inference costs. Experiments across six attack settings and thirteen datasets demonstrate that \textit{PBC} enhances CLIP robustness and generalizes across datasets. Although maintaining universality and sample independence may cause slight degradation on clean samples in some datasets, our results show that a single universal defensive perturbation can capture shared adversarial shift and transfer across samples, attacks, and tasks. This finding provides a promising direction for lightweight and scalable VLM security.

 \section*{Acknowledgements} 
This work was supported by the National Natural Science Foundation of China under Grants No. 62472057, U26A2064, and 62572079.
This work was also supported by the Open Fund of Sichuan Engineering Technology Research Center for Data Security and Privacy Protection (Grant No. SCDSPP-2026-4).

\bibliography{aaai2027}

@inproceedings{cpgc,
  title={One perturbation is enough: On generating universal adversarial perturbations against vision-language pre-training models},
  author={Fang, Hao and Kong, Jiawei and Yu, Wenbo and Chen, Bin and Li, Jiawei and Wu, Hao and Xia, Shu-Tao and Xu, Ke},
  booktitle={Proceedings of the 2025 IEEE/CVF International Conference on Computer Vision (ICCV'25)},
  pages={4090--4100},
  year={2025}
}

@inproceedings{CW,
  title={Towards evaluating the robustness of neural networks},
  author={Carlini, Nicholas and Wagner, David},
  booktitle={Proceedings of the 38th IEEE Symposium on Security and Privacy (S\&P'17)},
  pages={39--57},
  year={2017},
  organization={IEEE}
}

@inproceedings{xtransfer,
  title={X-Transfer Attacks: Towards Super Transferable Adversarial Attacks on CLIP},
  author={Hanxun Huang and Sarah Erfani and Yige Li and Xingjun Ma and James Bailey},
  booktitle={Proceedings of the 42nd International Conference on Machine Learning (ICML'25)},
  year={2025},
}

@inproceedings{ETU,
  title={Universal adversarial perturbations for vision-language pre-trained models},
  author={Zhang, Peng-Fei and Huang, Zi and Bai, Guangdong},
  booktitle={Proceedings of the 47th International ACM SIGIR Conference on Research and Development in Information Retrieval (SIGIR'24)},
  pages={862--871},
  year={2024}
}

@inproceedings{TTC,
  title={Clip is strong enough to fight back: Test-time counterattacks towards zero-shot adversarial robustness of clip},
  author={Xing, Songlong and Zhao, Zhengyu and Sebe, Nicu},
  booktitle={Proceedings of the 2025 IEEE/CVF Conference on Computer Vision and Pattern Recognition (CVPR'25)},
  pages={15172--15182},
  year={2025}
}

@inproceedings{DOC,
  title={Diversifying Counterattacks: Orthogonal Exploration for Robust CLIP Inference},
  author={Jiang, Chengze and Dong, Minjing and Shi, Xinli and Gui, Jie},
  booktitle={Proceedings of the 40th AAAI Conference on Artificial Intelligence (AAAI'26)},
  volume={40},
  number={7},
  pages={5359--5368},
  year={2026}
}

@inproceedings{RTPT,
  title={R-tpt: Improving adversarial robustness of vision-language models through test-time prompt tuning},
  author={Sheng, Lijun and Liang, Jian and Wang, Zilei and He, Ran},
  booktitle={Proceedings of the 2025 IEEE/CVF Conference on Computer Vision and Pattern Recognition (CVPR'25)},
  pages={29958--29967},
  year={2025}
}

@inproceedings{TAPT,
  title={Tapt: Test-time adversarial prompt tuning for robust inference in vision-language models},
  author={Wang, Xin and Chen, Kai and Zhang, Jiaming and Chen, Jingjing and Ma, Xingjun},
  booktitle={Proceedings of the 2025 IEEE/CVF Conference on Computer Vision and Pattern Recognition (CVPR'25)},
  pages={19910--19920},
  year={2025}
}

@inproceedings{AOM,
  title={On the zero-shot adversarial robustness of vision-language models: A truly zero-shot and training-free approach},
  author={Tong, Baoshun and Lai, Hanjiang and Pan, Yan and Yin, Jian},
   booktitle={Proceedings of the 2025 IEEE/CVF Conference on Computer Vision and Pattern Recognition (CVPR'25)},
  pages={19921--19930},
  year={2025}
}

@inproceedings{DefendClip,
  title={Defending CLIP via Noise-Induced Feature Dynamics for Training-Free, Zero-shot Adversarial Robustness},
  author={Brahma, Debarshi and Biswas, Soma},
   booktitle={Proceedings of the 2026 IEEE/CVF Conference on Computer Vision and Pattern Recognition (CVPR) Findings Track},
  pages={656--665},
  year={2026},
  doi={10.1109/CVPRF71909.2026.00067}
}

@inproceedings{MAC,
  title={When CLIP Sees More, It Fights Back Harder: Multi-View Guided Adaptive Counterattacks for Test-Time Adversarial Robustness},
  author={Kim, Sunoh and Um, Daeho},
  booktitle={Proceedings of the 2026 IEEE/CVF Conference on Computer Vision and Pattern Recognition (CVPR'26)},
  pages={15689--15699},
  year={2026}
}

@inproceedings{AT2,
  title={Overfitting in adversarially robust deep learning},
  author={Rice, Leslie and Wong, Eric and Kolter, Zico},
  booktitle={Proceedings of the 37th International Conference on Machine Learning (ICML'20)},
  pages={8093--8104},
  year={2020},
  organization={PMLR}
}

@article{AT_freel,
  title={Adversarial training for free!},
  author={Shafahi, Ali and Najibi, Mahyar and Ghiasi, Mohammad Amin and Xu, Zheng and Dickerson, John and Studer, Christoph and Davis, Larry S and Taylor, Gavin and Goldstein, Tom},
  journal={Advances in neural information processing systems},
  volume={32},
  year={2019}
}

@inproceedings{TeCOA,
  title={Understanding Zero-shot Adversarial Robustness for Large-Scale Models},
  author={Mao, Chengzhi and Geng, Scott and Yang, Junfeng and Wang, Xin and Vondrick, Carl},
  booktitle={International Conference on Learning Representations (ICLR'23)},
  year={2023}
}

@article{DBD,
  title={Adversarial attacks already tell the answer: Directional bias-guided test-time defense for vision-language models},
  author={Liu, Liangsheng and Chen, Si and Wu, Jiamin and Feng, Weiwei and Cheng, Zhixin and Yin, Xiaotian and Yang, Wenfei and Zhang, Tianzhu},
  journal={arXiv preprint arXiv:2606.06186},
  year={2026}
}

@inproceedings{Anti,
  title={Combating adversaries with anti-adversaries},
  author={Alfarra, Motasem and P{\'e}rez, Juan C and Thabet, Ali and Bibi, Adel and Torr, Philip HS and Ghanem, Bernard},
  booktitle={Proceedings of the 36th AAAI Conference on Artificial Intelligence (AAAI'22)},
  volume={36},
  number={6},
  pages={5992--6000},
  year={2022}
}

@inproceedings{PMG,
  title={Pre-trained model guided fine-tuning for zero-shot adversarial robustness},
  author={Wang, Sibo and Zhang, Jie and Yuan, Zheng and Shan, Shiguang},
  booktitle={Proceedings of the 2024 IEEE/CVF Conference on Computer Vision and Pattern Recognition (CVPR'24)},
  pages={24502--24511},
  year={2024}
}

@article{HD,
  title={Attacking adversarial attacks as a defense},
  author={Wu, Boxi and Pan, Heng and Shen, Li and Gu, Jindong and Zhao, Shuai and Li, Zhifeng and Cai, Deng and He, Xiaofei and Liu, Wei},
  journal={arXiv preprint arXiv:2106.04938},
  year={2021}
}

@techreport{tiny,
  title={Tiny ImageNet Visual Recognition Challenge},
  author={Le, Ya and Yang, Xuan},
  institution={Stanford University},
  year={2015}
}

@inproceedings{MSCOCO,
  title={Microsoft COCO: Common objects in context},
  author={Lin, Tsung-Yi and Maire, Michael and Belongie, Serge and Hays, James and Perona, Pietro and Ramanan, Deva and Doll{\'a}r, Piotr and Zitnick, C Lawrence},
  booktitle={Proceedings of the 13th European Conference on Computer Vision (ECCV'14)},
  pages={740--755},
  year={2014},
  organization={Springer}
}

@article{flickr30k,
  title={From image descriptions to visual denotations: New similarity metrics for semantic inference over event descriptions},
  author={Young, Peter and Lai, Alice and Hodosh, Micah and Hockenmaier, Julia},
  journal={Transactions of the association for computational linguistics},
  volume={2},
  pages={67--78},
  year={2014}
}

@techreport{cifar,
  title={Learning Multiple Layers of Features from Tiny Images},
  author={Krizhevsky, Alex},
  institution={University of Toronto},
  year={2009}
}

@inproceedings{STL10,
  title={An analysis of single-layer networks in unsupervised feature learning},
  author={Coates, Adam and Ng, Andrew and Lee, Honglak},
  booktitle={Proceedings of the Fourteenth International Conference on Artificial Intelligence and Statistics},
  series={Proceedings of Machine Learning Research},
  volume={15},
  pages={215--223},
  year={2011},
  publisher={PMLR}
}

@inproceedings{imagenet,
  title={Imagenet: A large-scale hierarchical image database},
  author={Deng, Jia and Dong, Wei and Socher, Richard and Li, Li-Jia and Li, Kai and Fei-Fei, Li},
  booktitle={Proceedings of the 2009 IEEE Conference on Computer Vision and Pattern Recognition (CVPR'09)},
  pages={248--255},
  year={2009},
  organization={IEEE}
}

@article{caltech101,
  title={One-shot learning of object categories},
  author={Fei-Fei, Li and Fergus, Robert and Perona, Pietro},
  journal={IEEE Trans. Pattern Anal. Mach. Intell.},
  volume={28},
  number={4},
  pages={594--611},
  year={2006},
  publisher={IEEE}
}

@techreport{caltech256,
  title={Caltech-256 Object Category Dataset},
  author={Griffin, Gregory and Holub, Alex and Perona, Pietro},
  institution={California Institute of Technology},
  number={CNS-TR-2007-001},
  year={2007}
}

@inproceedings{pet,
  title={Cats and dogs},
  author={Parkhi, Omkar M and Vedaldi, Andrea and Zisserman, Andrew and Jawahar, CV},
  booktitle={Proceedings of the 2012 IEEE Conference on Computer Vision and Pattern Recognition (CVPR'12)},
  pages={3498--3505},
  year={2012},
  organization={IEEE}
}

@inproceedings{flower,
  title={Automated flower classification over a large number of classes},
  author={Nilsback, Maria-Elena and Zisserman, Andrew},
  booktitle={Proceedings of the 6th Indian Conference on Computer Vision, Graphics and Image Processing (ICVGIP'08)},
  pages={722--729},
  year={2008},
  organization={IEEE}
}

@inproceedings{food,
  title={Food-101--mining discriminative components with random forests},
  author={Bossard, Lukas and Guillaumin, Matthieu and Van Gool, Luc},
  booktitle={Proceedings of the 13th European Conference on Computer Vision (ECCV'14)},
  pages={446--461},
  year={2014},
  organization={Springer}
}

@inproceedings{dtd,
  title={Describing textures in the wild},
  author={Cimpoi, Mircea and Maji, Subhransu and Kokkinos, Iasonas and Mohamed, Sammy and Vedaldi, Andrea},
  booktitle={Proceedings of the 2014 IEEE Conference on Computer Vision and Pattern Recognition (CVPR'14)},
  pages={3606--3613},
  year={2014}
}

@inproceedings{CLIP,
  title={Learning transferable visual models from natural language supervision},
  author={Radford, Alec and Kim, Jong Wook and Hallacy, Chris and Ramesh, Aditya and Goh, Gabriel and Agarwal, Sandhini and Sastry, Girish and Askell, Amanda and Mishkin, Pamela and Clark, Jack and others},
  booktitle={Proceedings of the 38th International Conference on Machine Learning (ICML'21)},
  pages={8748--8763},
  year={2021},
  organization={PMLR}
}

@inproceedings{zero_shot1,
  title={Visionzip: Longer is better but not necessary in vision language models},
  author={Yang, Senqiao and Chen, Yukang and Tian, Zhuotao and Wang, Chengyao and Li, Jingyao and Yu, Bei and Jia, Jiaya},
  booktitle={Proceedings of the 2025 IEEE/CVF Conference on Computer Vision and Pattern Recognition (CVPR'25)},
  pages={19792--19802},
  year={2025}
}

@inproceedings{zhou2024securely,
  title={Securely Fine-tuning Pre-trained Encoders Against Adversarial Examples},
  author={Zhou, Ziqi and Li, Minghui and Liu, Wei and Hu, Shengshan and Zhang, Yechao and Wan, Wei and Xue, Lulu and Zhang, Leo Yu and Yao, Dezhong and Jin, Hai},
  booktitle={Proceedings of the 2024 IEEE Symposium on Security and Privacy (SP'24)},
  year={2024}
}

@inproceedings{advclip,
  title={Advclip: Downstream-agnostic adversarial examples in multimodal contrastive learning},
  author={Zhou, Ziqi and Hu, Shengshan and Li, Minghui and Zhang, Hangtao and Zhang, Yechao and Jin, Hai},
  booktitle={Proceedings of the 32nd ACM International Conference on Multimedia (MM'23)},
  pages={6311--6320},
  year={2023}
}

@inproceedings{zhou2023downstream,
  title={Downstream-agnostic adversarial examples},
  author={Zhou, Ziqi and Hu, Shengshan and Zhao, Ruizhi and Wang, Qian and Zhang, Leo Yu and Hou, Junhui and Jin, Hai},
  booktitle={Proceedings of the 2023 IEEE/CVF International Conference on Computer Vision (ICCV'23)},
  pages={4345--4355},
  year={2023}
}

@inproceedings{zhou2025numbod,
  title={NumbOD: A Spatial-Frequency Fusion Attack Against Object Detectors},
  author={Zhou, Ziqi and Li, Bowen and Song, Yufei and Hu, Shengshan and Wan, Wei and Zhang, Leo Yu and Yao, Dezhong and Jin, Hai},
  booktitle={Proceedings of the 39th Annual AAAI Conference on Artificial Intelligence (AAAI'25)},
  year={2025}
}

@inproceedings{zhou2024darksam,
  title={Darksam: Fooling segment anything model to segment nothing},
  author={Zhou, Ziqi and Song, Yufei and Li, Minghui and Hu, Shengshan and Wang, Xianlong and Zhang, Leo Yu and Yao, Dezhong and Jin, Hai},
  booktitle={Proceedings of the 38th Annual Conference on Neural Information Processing Systems (NeurIPS'24)},
  year={2024}
}

@inproceedings{zhou2025sam2,
  title={Vanish into Thin Air: Cross-prompt Universal Adversarial Attacks for SAM2},
  author={Zhou, Ziqi and Hu, Yifan and Song, Yufei and Li, Zijing  and Hu, Shengshan and Zhang, Leo Yu  and Yao, Dezhong  and Zheng, Long  and Jin, Hai },
  booktitle={Proceedings of the 39th Annual Conference on Neural Information Processing Systems (NeurIPS'25)},
  year={2025}
}

@inproceedings{zhou2026universal,
  title={Universal Cross-Prompt Adversarial Attacks on Promptable Concept Segmentation},
  author={Zhou, Ziqi and Hu, Yifan and Song, Yufei and Jiang, Haowen and Wang, Xianlong and Hu, Shengshan and Yao, Dezhong and Zhang, Leo Yu},
  booktitle={Proceedings of the 40th Annual Conference on Neural Information Processing Systems (NeurIPS'26)},
  year={2026}
}

@inproceedings{wang2025advedm,
  title={ADVEDM: Fine-grained Adversarial Attack against VLM-based Embodied Agents},
  author={Wang, Yichen and Zhang, hangtao and Pan Hewen and Zhou, Ziqi and Wang, Xianlong and Guo, Peijin and Xue, lulu  and Hu, Shengshan and Li, Minghui and Zhang, Leo Yu  and Yao },
  booktitle={Proceedings of the 39th Annual Conference on Neural Information Processing Systems (NeurIPS'25)},
  year={2025}
}

@inproceedings{wang2025breaking,
  title={Breaking Barriers in Physical-World Adversarial Examples: Improving Robustness and Transferability via Robust Feature},
  author={Wang, Yichen and Chou, Yuxuan and Zhou, Ziqi and Zhang, Hangtao and Wan, Wei and Hu, Shengshan and Li, Minghui},
  booktitle={Proceedings of the 39th Annual AAAI Conference on Artificial Intelligence (AAAI'25)},
  year={2025}
}

@inproceedings{song2025segment,
  title={PB-UAP: Hybrid Universal Adversarial Attack For Image Segmentation.},
  author={Song, Yufei and Zhou, Ziqi and Li, Minghui and Wang, Xianlong and Deng, Menghao and  Wan, Wei and Hu, Shengshan and Zhang, Leo Yu},
  booktitle={Proceedings of the IEEE International Conference on Acoustics, Speech, and Signal Processing (ICASSP'25)},
  year={2025}
}

@inproceedings{li2024transferable,
  title={Transferable adversarial facial images for privacy protection},
  author={Li, Minghui and Wang, Jiangxiong and Zhang, Hao and Zhou, Ziqi and Hu, Shengshan and Pei, Xiaobing},
  booktitle={Proceedings of the 32nd ACM International Conference on Multimedia (ACM MM'24)},
  pages={10649--10658},
  year={2024}
}

@article{song2025seg,
  title={SegTrans: Transferable Adversarial Examples for Segmentation Models},
  author={Song, Yufei and Zhou, Ziqi and Lu, Qi and Zhang, Hangtao and Hu, Yifan and Xue, Lulu and Hu, Shengshan and Li, Minghui and Zhang, Leo Yu},
  journal={IEEE Transactions on Multimedia},
  year={2025}
}

@inproceedings{song2026erosion,
  title={Erosion Attack for Adversarial Training to Enhance Semantic Segmentation Robustness},
  author={Song, Yufei and Zhou, Ziqi and Deng, Menghao and Hu, Yifan and Hu, Shengshan and Li, Minghui and Zhang, Leo Yu},
  booktitle={Proceedings of the IEEE International Conference on Acoustics, Speech, and Signal Processing (ICASSP'26)},
  year={2026}
}

@inproceedings{yan2026vfacamou,
  title={VFACamou: View-Fused Adversarial Camouflage for Environment-Adaptive Physical Evasion},
  author={Yan, Shihui and Liu, Hu and Shi, Junyu and Zhu, Zihui and Zhou, Ziqi and Song, Yufei and Geng, Youming and Li, Minghui and Hu, Shengshan},
  booktitle={Proceedings of the IEEE International Conference on Multimedia and Expo (ICME'26)},
  year={2026}
}

@inproceedings{lu2026pretrain,
  title={From Pretrain to Pain: Adversarial Vulnerability of Video Foundation Models Without Task Knowledge},
  author={Lu, Hui and Yu, Yi and Xia, Song and Yang, Yiming and Rajan, Deepu and Ng, Boon Poh and Kot, Alex and Jiang, Xudong},
  booktitle={Proceedings of the 40th Annual AAAI Conference on Artificial Intelligence (AAAI'26)},
  year={2026}
}

@article{yu2025towards,
  title={Towards Model Resistant to Transferable Adversarial Examples via Trigger Activation},
  author={Yu, Yi and Xia, Song and Lin, Xun and Kong, Chenqi and Yang, Wenhan and Lu, Shijian and Tan, Yap-Peng and Kot, Alex C},
  journal={IEEE Transactions on Information Forensics and Security},
  year={2025}
}

\newpage
\appendix
\section{Problem Formulation}
\label{A1}
We consider a VLM under image-space adversarial attacks. Given a clean image $x_i \in \mathcal{D}$, where $\mathcal{D}$ denotes the test data distribution, an attacker constructs an adversarial example as
$x_i^{adv}=x_i+\delta_i^{atk}$, where the perturbation $\delta_i^{atk}$ is constrained by $\|\delta_i^{atk}\|_{p}\leq\epsilon^{atk}$ and is optimized to maximize an adversarial objective against the model. Specifically, adversarial examples are generated using an undefended source VLM, after which a universal PBC defense perturbation is applied to the adversarial samples to evaluate model robustness. PBC is not incorporated into the attack optimization.

\subsection{Universal Test-time Counterattack.}
To overcome the limitations of sample-wise recovery, we formulate a universal test-time counterattack objective that learns a universal defensive perturbation $\delta^{udp}$ over the data distribution to restore adversarial representations:
\begin{equation}
\label{eq:3-1-2}
\delta^{udp}
=
\arg \min_{\|\delta\|_{p} \le \epsilon^{udp}}
\mathbb{E}_{x_i \sim \mathcal{D}}
\left[
\mathcal{J}(\mathcal{F}(x_i^{adv}),\mathcal{F}(x_i^{adv}+\delta),p_i)
\right],
\end{equation}
where $\mathcal{F}(\cdot)$ represents the frozen CLIP visual encoder, $p_i$ denotes the robust semantic prototype defined in Eq.~\ref{eq:3-4-4}, and $\mathcal{J}(\cdot)$ represents the optimization loss. Unlike per-sample optimization, Eq.~\ref{eq:3-1-2} learns a universal defensive perturbation over the data distribution, enabling generalization across test samples without individual optimization during test time.

\section{Implementation Details}
\label{A2}
To evaluate the cross-attack robustness, we conduct experiments under six representative white-box attacks, including conventional image-based attacks (PGD, CW, AutoAttack), 
generative attacks (C-PGC~\cite{cpgc}), 
and universal adversarial attacks (ETU~\cite{ETU}, X-Transfer~\cite{xtransfer}). All conventional gradient-based image attacks are performed under an $L_{\infty}$ constraint with a perturbation budget of $\epsilon_{atk}=4/255$, a step size of $1/255$, and 10 attack iterations. For VLM-specific attacks, including ETU and C-PGC, the perturbation budget is set to $\epsilon_{atk}=12/255$ following their implementations. For our \textit{PBC}, the maximum perturbation budget is set to $\epsilon_{udp}=14/255$. All experiments are implemented using PyTorch 2.6.0 and CUDA 12.6 and conducted on NVIDIA RTX 3090 GPUs.

\section{Quantitative Analysis of Shared Adversarial Shift}
\label{app:shared_adversarial_shift}

To quantitatively validate the observed Shared Adversarial Shift, we analyze the feature displacements induced by adversarial attacks from three complementary perspectives: pairwise directional similarity, principal component analysis (PCA), and alignment with the global mean shift.
Given the clean and adversarial features of the $i$-th sample, denoted by $\mathbf{F}_{\mathrm{clean}}^i$ and $\mathbf{F}_{\mathrm{adv}}^i$, respectively, we define its adversarial feature displacement as
\begin{equation}
\mathbf{d}_i =
\mathbf{F}_{\mathrm{clean}}^i -
\mathbf{F}_{\mathrm{adv}}^i.
\end{equation}
We conduct the analysis on STL-10 under PGD attacks and further examine its consistency under CW attacks and on CIFAR-10.

\paragraph{1) Pairwise Directional Similarity.}
We first measure the directional similarity between the feature displacements of different samples. Specifically, we compute the cosine similarity for all pairs of displacement vectors and report their average:
\begin{equation}
S_{\mathrm{pair}} =
\frac{2}{n(n-1)}
\sum_{i=1}^{n-1}
\sum_{j=i+1}^{n}
\frac{\mathbf{d}_i^\top \mathbf{d}_j}
{\|\mathbf{d}_i\|_2\|\mathbf{d}_j\|_2}.
\end{equation}
For STL-10 under PGD attacks, the mean pairwise cosine similarity is $0.58$. This value remains consistent when changing the attack to CW ($0.59$) or the dataset to CIFAR-10 ($0.64$). These results indicate that adversarial feature displacements across different samples exhibit substantial directional similarity.

\paragraph{2) Principal Component Analysis.}
We further investigate whether the displacement vectors exhibit dominant directions in their overall distribution. We stack all displacement vectors into a matrix
\begin{equation}
\mathbf{D} =
\begin{bmatrix}
\mathbf{d}_1^\top \\
\mathbf{d}_2^\top \\
\vdots \\
\mathbf{d}_n^\top
\end{bmatrix}
\in \mathbb{R}^{n \times d},
\end{equation}
and perform PCA on this matrix. We report the explained variance ratios of the leading principal components, referred to as PCA energy. For STL-10 under PGD attacks, the first principal component accounts for $0.156$ of the total variance, while the top five components jointly account for $0.355$. Similar results are observed under CW attacks (Top-1: $0.149$; Top-5: $0.342$) and on CIFAR-10 (Top-1: $0.144$; Top-5: $0.351$). These results suggest that the displacement distribution contains concentrated low-dimensional structure rather than being entirely random.

\paragraph{3) Alignment with the Global Mean Shift.}
Finally, we examine the alignment between individual displacement vectors and their global mean direction. We define the mean displacement vector as
\begin{equation}
\mathbf{d}_{\mathrm{mean}} =
\frac{1}{n}\sum_{i=1}^{n}\mathbf{d}_i.
\end{equation}
We then compute the cosine similarity between each individual displacement and the global mean displacement, and report the mean and standard deviation across all samples:
\begin{equation}
S_{\mathrm{global}}^i =
\frac{\mathbf{d}_i^\top \mathbf{d}_{\mathrm{mean}}}
{\|\mathbf{d}_i\|_2\|\mathbf{d}_{\mathrm{mean}}\|_2}.
\end{equation}
For STL-10 under PGD attacks, the mean and standard deviation are $0.7631$ and $0.04$, respectively. The results remain consistent under CW attacks (Mean: $0.7714$; Std: $0.04$) and on CIFAR-10 (Mean: $0.8012$; Std: $0.04$). The high mean cosine similarities and relatively low standard deviations indicate that individual adversarial feature displacements are consistently aligned with a shared global direction.
Overall, these three complementary analyses provide quantitative evidence that adversarial feature displacements exhibit a dominant cross-sample shared direction, rather than behaving as independent random shifts. This observation supports the existence of Shared Adversarial Shift in the feature space of VLMs.

\section{Adaptive Attack Evaluation}
\label{app:adaptive_attack}

We further evaluate the robustness of PBC against two types of adaptive attacks: (1) defense-aware gradient-based attacks specifically designed to circumvent the PBC defense mechanism (Row 4), and (2) PGD, CW, and AutoAttack (AA) attacks conducted with knowledge of a specific UDP (Rows 1--3).
For per-sample adaptive attacks, we perform $R$ random restarts and report the robust accuracy under the strongest attack for each sample. The resulting robust accuracy (\%) on Caltech101, STL-10, and CIFAR-10 is reported in Table~\ref{tab:adaptive_attack}.
The results show that although defense-aware adaptive attacks and attacks with knowledge of a specific UDP can weaken the effectiveness of PBC, PBC still maintains favorable adversarial robustness across the evaluated datasets.

\begin{table}[t]
\centering
\caption{Robust accuracy (\%) under adaptive attacks with knowledge of a specific UDP and defense-aware attacks.}
\label{tab:adaptive_attack}
\begin{tabular}{lccc}
\toprule
Attack & Caltech101 & STL-10 & CIFAR-10 \\
\midrule
PGD & 48.77 & 61.15 & 50.59 \\
CW & 50.79 & 60.16 & 49.17 \\
AA & 60.27 & 71.03 & 65.90 \\
Defense-aware & 64.63 & 78.99 & 53.94 \\
\bottomrule
\end{tabular}
\end{table}

\end{document}